\documentclass[a4paper,fleqn]{cas-sc}

\usepackage[authoryear,longnamesfirst]{natbib}
\usepackage{amsmath,amssymb}
\usepackage{booktabs}
\usepackage{array}
\usepackage{tabularx}
\usepackage{makecell}
\usepackage{graphicx}
\usepackage{xurl}
\usepackage{flafter}
\usepackage[section]{placeins}

\newcommand{\cmark}{\checkmark}
\newcommand{\xmark}{$\times$}
\begin{document}
\let\WriteBookmarks\relax

\shorttitle{BBPS-Guided Semantic Priors for Fecal Segmentation}
\shortauthors{Yi Xiao et al.}

\title[mode=title]{Boston Bowel Preparation Scale-Guided Semantic Priors for Prompt-Free Fecal Segmentation in Colonoscopy Images}

% Author information restored from Title_Page.tex.
\author[1]{Yi Xiao}\fnmark[1]
\author[3]{Zhiyu Dong}\fnmark[1]
\author[1]{Chenye Zheng}\fnmark[1]
\author[1,2]{Sheng Lian}
\author[3]{Danian Ji}\cormark[1]
\ead{arctg4@163.com}
\author[1,2]{Linhai Zhuo}\cormark[1]
\ead{linhaizhuo@fzu.edu.cn}

\affiliation[1]{organization={College of Computer and Data Science, Fuzhou University},
  addressline={Qishan Campus, No. 2 Wulongjiang North Avenue, Fuzhou University Town, Minhou County},
  city={Fuzhou}, state={Fujian}, postcode={350108}, country={China}}
\affiliation[2]{organization={Fujian Key Laboratory of Network Computing and Intelligent Information Processing (Fuzhou University)},
  addressline={Qishan Campus, No. 2 Wulongjiang North Avenue, Fuzhou University Town, Minhou County},
  city={Fuzhou}, state={Fujian}, postcode={350108}, country={China}}
\affiliation[3]{organization={Department of Gastrointestinal Endoscopy, Huadong Hospital, Fudan University},
  addressline={No. 221 West Yan'an Road, Jing'an District},
  city={Shanghai}, postcode={200040}, country={China}}

\fntext[1]{These authors contributed equally to this work.}
\cortext[1]{Corresponding authors. Correspondence should primarily be addressed to Linhai Zhuo.}

\begin{abstract}
Automatic fecal segmentation in colonoscopy images is important for bowel preparation assessment, image quality control, invalid-frame filtering, and downstream computer-aided diagnosis. Existing studies usually formulate bowel cleanliness analysis as image-level grading or rely mainly on local visual features for segmentation, leaving clinically meaningful global cleanliness information underused for pixel-level delineation. We propose BBPS-PriSeg, a deployment-oriented automatic fecal segmentation framework that converts the Boston Bowel Preparation Scale (BBPS) from an image-level clinical score into a semantic prior for segmentation. The framework jointly models ordinal bowel-preparation cleanliness semantics and feces-presence semantics, and transforms them into sparse and dense conditioning priors for mask decoding. Unlike box-prompt-based segmentation, BBPS-PriSeg performs inference without manual or automatically generated bounding-box prompts. We constructed a colonoscopy image dataset containing 2240 images, each paired with a Boston Bowel Preparation Scale label and a pixel-wise fecal annotation. Compared with a full-image box baseline based on the Medical Segment Anything Model (MedSAM), BBPS-PriSeg improved the overall Dice similarity coefficient from 91.46\% to 92.56\% and the positive-sample Dice similarity coefficient from 89.89\% to 90.68\%, while maintaining the same false-positive rate of 1.96\% on negative samples. These results show that clinically interpretable bowel-preparation knowledge can be converted into segmentation-oriented conditioning information, providing a practical artificial intelligence component for automatic fecal segmentation in colonoscopy image analysis systems.
\end{abstract}

% Journal-specific highlights (retained in source, not printed in preprint).
% \begin{highlights}
% \item Boston Bowel Preparation Scale semantics are converted into segmentation priors.
% \item Ordinal cleanliness and feces-presence cues jointly guide mask decoding.
% \item Prompt-free fecal segmentation is achieved without box prompts at inference.
% \item A paired Boston Bowel Preparation Scale and mask dataset is constructed.
% \item Semantic priors improve Dice over a MedSAM full-image-box baseline.
% \end{highlights}


\maketitle

\section{Introduction}

Colonoscopy is widely used for colorectal cancer screening and the detection of intestinal lesions. Clear visualization of the colonic mucosa is essential for a high-quality examination, because subtle lesion cues, such as small polyps, inflammation, vascular changes, or bleeding, can only be reliably assessed when the mucosal surface is sufficiently exposed. In routine clinical practice, however, residual fecal material often remains in the bowel lumen despite bowel preparation. Such contamination may partially or completely obscure the mucosal surface, reduce image visibility, increase the risk of missed lesions, and interfere with the objective assessment of bowel preparation quality. Recent colonoscopy quality indicators continue to regard bowel preparation adequacy as a priority quality measure, and recommend standardized assessment using validated bowel preparation scales such as the Boston Bowel Preparation Scale (BBPS)~\citep{rex2024quality}.

These challenges create a need for automatic analysis of fecal contamination in colonoscopy images. In recent years, artificial intelligence has been increasingly explored for automatic bowel preparation assessment, including BBPS-related scoring from colonoscopy images, video clips, and full colonoscopy videos~\citep{lee2024automatic,yao2024validation,cold2025bowel}. Existing quality assessment methods usually provide image-level or video-level scores, which are useful for global evaluation but cannot precisely indicate where fecal material appears or how much mucosal area is affected. In contrast, pixel-level fecal segmentation can localize contaminated regions and quantify their spatial extent, thereby providing more fine-grained and interpretable information for bowel preparation assessment. It can also support image quality control, invalid-frame filtering, and subsequent lesion analysis by explicitly identifying regions affected by fecal occlusion.

\begin{figure}[pos=htbp]
    \centering
    \includegraphics[width=0.88\textwidth, height=0.52\textheight,keepaspectratio]{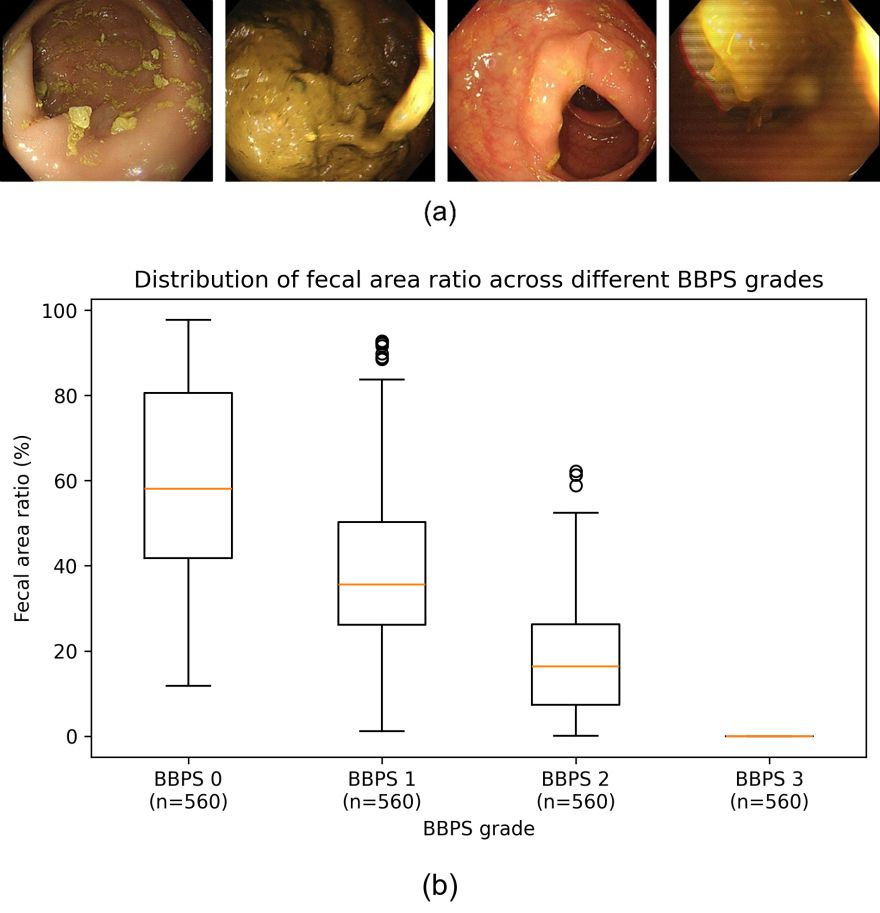}
    \caption{Motivation and characteristics of fecal contamination in colonoscopy images. (a) Representative challenging cases showing irregular morphology, large scale variation, weak boundaries, scattered distribution, and visual ambiguity of fecal regions, which may be confused with mucosal texture, liquid reflection, and complex backgrounds. (b) Distribution of fecal area ratio across BBPS grades. Overall, fecal coverage decreases as the BBPS grade increases; however, the distributions are not perfectly separable, suggesting that BBPS should be regarded as a soft global semantic prior rather than a direct substitute for pixel-level fecal segmentation.}
    \label{fig:motivation}
\end{figure}

However, automatic fecal segmentation in colonoscopy images remains challenging. Fecal contamination often presents irregular shapes, large scale variations, weak boundaries, and scattered spatial distributions. Its appearance can also be similar to mucosal texture, liquid reflection, bubbles, and other complex background patterns, as shown in Fig.~\ref{fig:motivation}(a). These factors make fecal regions difficult to distinguish based on local visual cues alone, leading to missed detections or false segmentations~\citep{akbari2018adaptive,freedman2020detecting}.

These local ambiguities suggest that fecal segmentation should not rely only on appearance-level features. In colonoscopy images, fecal residue is closely associated with the overall cleanliness status of the bowel. Such global cleanliness information can provide contextual cues for interpreting uncertain local regions, especially when fecal areas are small, weakly contrasted, or visually similar to the background. However, existing fecal segmentation methods mainly focus on local visual appearance modeling, with limited use of high-level cleanliness-related semantics~\citep{wang2022use}. This limitation may reduce their robustness in complex backgrounds, weak-boundary regions, and difficult samples.

To introduce clinically meaningful cleanliness semantics, we use the Boston Bowel Preparation Scale (BBPS) as an auxiliary prior~\citep{lai2009boston, calderwood2010comprehensive}. BBPS is widely used to evaluate bowel preparation quality and describes the overall cleanliness level of bowel segments. Although BBPS does not provide precise fecal boundaries, it is closely related to the amount of fecal residue. As shown in Fig.~\ref{fig:motivation}(b), higher BBPS grades indicate better bowel cleanliness, and the fecal area ratio generally decreases as the BBPS grade increases. This relationship indicates that BBPS can provide useful global semantic cues for fecal segmentation. However, translating image-level BBPS semantics into effective guidance for pixel-level segmentation remains non-trivial.

Although BBPS provides clinically meaningful global information for fecal segmentation in colonoscopy images, two major challenges remain. First, the lack of fecal segmentation datasets with both BBPS scores and pixel-wise annotations limits the exploration of cleanliness-aware segmentation, where global cleanliness semantics are used to guide local fecal region prediction. Second, BBPS essentially describes the overall cleanliness status rather than the precise boundaries of local fecal regions. Although BBPS is correlated with fecal coverage, this relationship is not a strict one-to-one mapping. As shown in Fig.~\ref{fig:motivation}(b), the distributions of fecal area ratios still overlap across adjacent BBPS grades. Therefore, BBPS is more suitable as a soft global semantic prior than as a direct surrogate for pixel-level foreground determination \citep{calderwood2014boston,clark2016quantification}.

To address these issues, this study investigates automatic fecal segmentation from both dataset construction and model design perspectives. First, we construct a colonoscopy image dataset that simultaneously contains BBPS grade labels and pixel-wise fecal region annotations, providing a data foundation for jointly modeling global cleanliness semantics and local fecal segmentation. Second, we propose BBPS-PriSeg, a BBPS-guided semantic prior framework for automatic fecal segmentation in colonoscopy images. It converts BBPS-derived cleanliness semantics into global priors to guide pixel-level fecal segmentation. Specifically, the proposed framework jointly models BBPS cleanliness semantics and feces-presence semantics, and further transforms them into implicit sparse and dense priors to condition the mask decoding process. A lightweight Mamba-based variant is also included to improve computational efficiency while preserving segmentation performance. Extensive experimental results demonstrate that the proposed BBPS-PriSeg can effectively convert global cleanliness knowledge encoded by BBPS into useful prior information for pixel-level fecal segmentation.

The main contributions of this study are summarized as follows:
\begin{enumerate}
    \item We construct a colonoscopy image dataset with both BBPS grade labels and pixel-wise fecal region annotations, providing a data foundation for investigating the relationship between global bowel cleanliness semantics and local fecal segmentation.
    \item We propose BBPS-PriSeg, a deployment-oriented automatic fecal segmentation framework that extends BBPS from an image-level cleanliness label to a global semantic prior for pixel-level fecal segmentation. By jointly modeling BBPS cleanliness semantics and feces-presence semantics, the proposed framework provides effective conditional guidance for mask decoding.
    \item We systematically evaluate the proposed method through main comparisons, ablation studies, BBPS-stratified analysis, efficiency evaluation, and statistical significance testing. Furthermore, we develop a Mamba-based efficient deployment variant, offering a practical accuracy--efficiency trade-off for automatic colonoscopy image analysis.
\end{enumerate}

\FloatBarrier

\section{Related Work}

\subsection{Fecal Segmentation in Colonoscopy Images}

Compared with image-level bowel cleanliness assessment, fecal region segmentation focuses more directly on the spatial localization and quantitative analysis of contaminated areas. It can therefore provide more fine-grained information for bowel preparation assessment, image quality control, and subsequent computer-aided diagnosis. According to the technical strategies used for modeling fecal regions, existing studies can be broadly grouped into three categories: pixel-level semantic segmentation based on convolutional encoder--decoder networks, region segmentation and area quantification for bowel cleanliness assessment, and multi-class semantic segmentation for colonoscopy quality evaluation.

The first category directly formulates the recognition of fecal material or residual contamination as a pixel-level semantic segmentation task. For example, \citet{wang2022use} proposed an automatic segmentation method based on U-Net to segment fecal material in colonoscopy images, with the aim of supporting objective evaluation of bowel preparation quality. The second category usually first extracts regions such as stool, feces, or mucosal tissue, and then performs cleanliness quantification based on area ratios or pixel proportions. For instance, \citet{bo2023ccra} proposed a colon cleanliness rating algorithm, namely CCRA, which estimates the stool area in each video frame to assist colon cleanliness scoring. \citet{cold2025development} developed the Open-Source Automatic Bowel Preparation Scale (OSABPS), which automatically quantifies the ratio between feces pixels and mucosal tissue pixels to construct an objective bowel preparation scale. The third category incorporates fecal contamination into a broader colonoscopy quality assessment framework. For example, \citet{vulpoi2025deep} adopted semantic segmentation networks to model multiple quality-related regions for objective colonoscopy quality evaluation.

Overall, these studies indicate that region-level modeling of fecal material or contamination is practically useful for bowel preparation assessment and colonoscopy quality analysis. However, most existing methods are still primarily driven by local visual features for segmentation or area quantification, with limited explicit use of clinically interpretable global cleanliness semantics, such as BBPS, as segmentation priors. In addition, many previous studies mainly focus on cleanliness scoring or quality assessment as the final output, rather than systematically optimizing fecal segmentation as an independent task for fully automatic deployment. Therefore, how to convert clinically meaningful global cleanliness knowledge into effective conditional information for pixel-level segmentation remains insufficiently explored.

\subsection{Automatic BBPS assessment for bowel preparation quality}

The Boston Bowel Preparation Scale is a widely used clinical criterion for evaluating bowel preparation quality, with validation studies and reviews supporting its reliability, segment-level scoring design, and practical adequacy thresholds \citep{kastenberg2018bowel}. Accordingly, a number of studies have attempted to automate BBPS-related scoring or classification using deep learning. \citet{zhou2020novel} proposed the ENDOANGEL system, which uses deep convolutional neural networks to assess bowel preparation quality in colonoscopy images and periodically outputs cleanliness scores during colonoscopy videos. \citet{low2022automated} developed a DenseNet-169-based model for both four-grade BBPS classification and binary adequacy prediction, namely BBPS $<2$ versus BBPS $\geq 2$. \citet{lee2022artificial} trained convolutional neural network models to identify video frames suitable for BBPS scoring and to predict expert-annotated BBPS segment scores. More recently, \citet{lee2024automatic} developed and clinically evaluated an AI model for automatic bowel preparation assessment across still images, video clips, and full colonoscopy videos. These studies demonstrate that deep learning models can learn global cleanliness-related semantic representations from colonoscopy images or video frames.

Subsequent studies have further extended automatic BBPS assessment to video-level evaluation and clinical validation. \citet{zhou2021multi} conducted a multi-step validation of the e-BBPS system, in which automated BBPS evaluation was organized into a more fine-grained quantitative scoring framework, and its association with adenoma detection rate was further analyzed. \citet{feng2023development} proposed the ViENDO system, which uses Information-Net to filter video frames unsuitable for scoring and applies BBPS-Net to assess bowel preparation quality in short video clips and complete withdrawal videos. \citet{yao2024validation} further validated the clinical value of artificial intelligence-based bowel preparation assessment in screening colonoscopy. A recent systematic review also suggested that AI-based bowel preparation assessment may reduce subjectivity in human rating, while emphasizing the need for rigorous validation before routine clinical deployment \citep{cold2025bowel}.

In general, existing automatic BBPS studies mainly treat BBPS as the final prediction target at the image, frame, clip, bowel-segment, or examination level. In contrast, relatively little attention has been paid to how BBPS cleanliness semantics can be transformed into conditional information to guide pixel-level fecal region segmentation. Therefore, extending BBPS from a global scoring target to a clinically interpretable prior for local segmentation remains a meaningful research direction.

\subsection{Medical Image Segmentation and Promptable Foundation Models}

With the development of deep learning, medical image segmentation methods have evolved from early fully convolutional networks to encoder--decoder frameworks based on convolutional neural networks, Transformers \citep{vaswani2017attention}, and hybrid architectures. U-Net and its variants have achieved widespread success in various medical image segmentation tasks by using multi-scale feature fusion and skip connections \citep{ronneberger2015u}. Subsequently, methods such as DeepLabV3 \citep{chen2017rethinking}, CE-Net \citep{gu2019net}, and UNet++ \citep{zhou2019unet++} further improved contextual modeling and representation learning for complex anatomical structures. In recent years, models such as FCBFormer \citep{sanderson2022fcn}, Polyp-PVT \citep{dong2021polyp}, and ESFPNet \citep{chang2023esfpnet} have also demonstrated strong performance in endoscopic image segmentation tasks.

More recently, promptable segmentation foundation models have influenced medical image segmentation. The Segment Anything Model (SAM) introduced a general promptable segmentation paradigm trained with large-scale natural-image masks \citep{kirillov2023segment}. However, direct transfer to medical images can be limited by domain gaps and weak-boundary or low-contrast targets; MedSAM therefore fine-tuned SAM on large-scale medical image--mask pairs, while adapter-based methods such as Med-SA further investigated parameter-efficient medical-domain adaptation \citep{ma2024segment,wu2025medical}. These studies suggest that promptable foundation models provide valuable pretrained representations, but also highlight the need for task-specific adaptation and automatic prompt-free deployment strategies in specialized clinical scenarios.

Although these methods provide important foundations for medical and endoscopic image segmentation, fecal segmentation in colonoscopy images has its own task-specific characteristics. Compared with polyps, surgical instruments, or other relatively salient lesions, fecal contamination is often more scattered, more variable in scale, weaker in boundary definition, and more easily confused with mucosal texture, liquid reflection, and complex backgrounds. More importantly, whether a region should be identified as fecal foreground depends not only on local visual evidence, but also on the overall bowel cleanliness status of the image. Therefore, conventional segmentation paradigms that rely mainly on local appearance modeling may be insufficient for achieving robust performance in difficult fecal segmentation cases.

This observation motivates the present study. Rather than treating global bowel cleanliness information and local fecal segmentation as two isolated tasks, we investigate how BBPS-related clinical semantics can be reformulated as segmentation-oriented priors. By integrating ordinal BBPS cleanliness semantics and feces-presence semantics into the mask decoding process, the proposed framework aims to improve automatic fecal segmentation under a deployment-oriented, prompt-free inference setting.

\section{Materials and methods}

\subsection{Dataset construction}

To investigate Boston Bowel Preparation Scale-guided fecal segmentation, we constructed a colonoscopy image dataset with both image-level Boston Bowel Preparation Scale grade labels and pixel-wise fecal region annotations. The dataset consisted of retrospectively collected static colonoscopy images and frames extracted from colonoscopy videos at Huadong Hospital. During data preparation, video frames were sampled at fixed time intervals, and blurred frames or frames corresponding to washing, staining, or procedure-related scenes were excluded or replaced by neighboring clear frames.

Each candidate image was independently scored by three experienced endoscopists according to the Boston Bowel Preparation Scale criterion. In this study, the segment-level Boston Bowel Preparation Scale was adapted to image-level grading based on the visible field of view: grade 0 indicated severe fecal contamination with poor mucosal visibility; grade 1 indicated substantial residual stool or opaque fluid with limited mucosal visibility; grade 2 indicated minor residual stool, staining, or opaque fluid with generally adequate mucosal visibility; and grade 3 indicated a clean field with no visible residual stool or opaque fluid. Only images with complete agreement among the three experts were included in the final dataset to reduce subjective bias in cleanliness grading. Pixel-wise fecal region annotation was then performed for all included images. Two experts independently annotated fecal regions, and regions with disagreement were further reviewed by a third expert to obtain the final mask annotation. Each image in the dataset was associated with an image-level BBPS label and a corresponding pixel-wise fecal mask, providing paired global cleanliness information and local fecal contamination supervision.

The final dataset contained 2240 colonoscopy images with pixel-wise fecal mask annotations. To support BBPS-guided fecal segmentation, each image was also assigned an image-level BBPS grade ranging from 0 to 3. The dataset was split into training, validation, and test sets with 1600, 240, and 400 images, respectively. In this study, positive samples were defined as images containing annotated fecal regions, whereas negative samples were defined as images without any annotated fecal regions. The detailed distributions of BBPS grades and positive/negative samples are shown in Table~\ref{tab:dataset}.

This single-center retrospective study was conducted at Huadong Hospital and was approved by the Ethics Committee of Huadong Hospital (approval number 20240138). The study protocol was registered at ClinicalTrials.gov under the registration number NCT07150130. The requirement for informed consent was waived because all colonoscopy images and video frames were retrospectively collected and anonymized. All patient-identifiable information and examination-related identifiable metadata were removed before annotation and model development.

\begin{table}[pos=htbp]
\caption{Dataset distribution across training, validation, and test subsets. Each BBPS column reports the number of positive/negative samples.}
\label{tab:dataset}
\centering
\resizebox{0.8\textwidth}{!}{%
\begin{tabular}{lccccccc}
\toprule
Dataset Split & BBPS 0 & BBPS 1 & BBPS 2 & BBPS 3 & Total Positive & Total Negative & Total \\
\midrule
Train & 400/0 & 400/0 & 396/4 & 0/400 & 1196 & 404 & 1600 \\
Val   & 60/0  & 60/0  & 60/0  & 0/60  & 180  & 60  & 240 \\
Test  & 100/0 & 100/0 & 98/2  & 0/100 & 298  & 102 & 400 \\
\bottomrule
\end{tabular}}
\end{table}

\subsection{Problem Formulation}

Automatic fecal segmentation aims to identify fecal contamination regions at the pixel level in colonoscopy images. Let 
\(\mathcal{D}=\{(x_i,y_i,g_i,h_i)\}_{i=1}^{N}\) denote the training dataset, where 
\(x_i \in \mathbb{R}^{H \times W \times 3}\) is a colonoscopy image and 
\(y_i \in \{0,1\}^{H \times W}\) is the corresponding binary fecal mask. Pixels with 
\(y_i=1\) indicate fecal regions, whereas pixels with \(y_i=0\) indicate background. For images without visible fecal contamination, \(y_i\) is an empty mask with all pixels labeled as background.

In addition to the pixel-wise mask, each image is associated with two image-level semantic labels. The first label is the BBPS grade 
\(g_i \in \{0,1,2,3\}\), which describes the global bowel cleanliness level. The second label is the feces-presence label 
\(h_i \in \{0,1\}\), which indicates whether the image contains fecal regions. Specifically, \(h_i=1\) if \(y_i\) contains at least one foreground pixel, and \(h_i=0\) otherwise. Therefore, \(g_i\) provides global cleanliness semantics, while \(h_i\) provides image-level feces-presence semantics derived from the segmentation mask.

The proposed model takes \(x_i\) as input and predicts a fecal segmentation mask \(\hat{y}_i\). Meanwhile, the auxiliary predictions \(\hat{g}_i\) and \(\hat{h}_i\) are used to learn cleanliness-related and feces-presence-related semantic representations. The overall mapping can be formulated as
\begin{equation}
    f_{\theta}(x_i) = (\hat{y}_i,\hat{g}_i,\hat{h}_i),
    \label{eq:mapping}
\end{equation}
where \(\hat{y}_i \in [0,1]^{H \times W}\) denotes the predicted fecal probability map, \(\hat{g}_i\) denotes the predicted BBPS semantics, and \(\hat{h}_i\) denotes the predicted feces-presence semantics. In this study, the auxiliary semantic predictions are further converted into priors to guide the mask decoding process, so that global cleanliness information can support local pixel-level fecal segmentation.

\subsection{Proposed BBPS-PriSeg}

\subsubsection{Overall Architecture}

\begin{figure}[pos=htbp]
    \centering
    \includegraphics[width=0.95\textwidth, height=0.75\textheight,keepaspectratio]{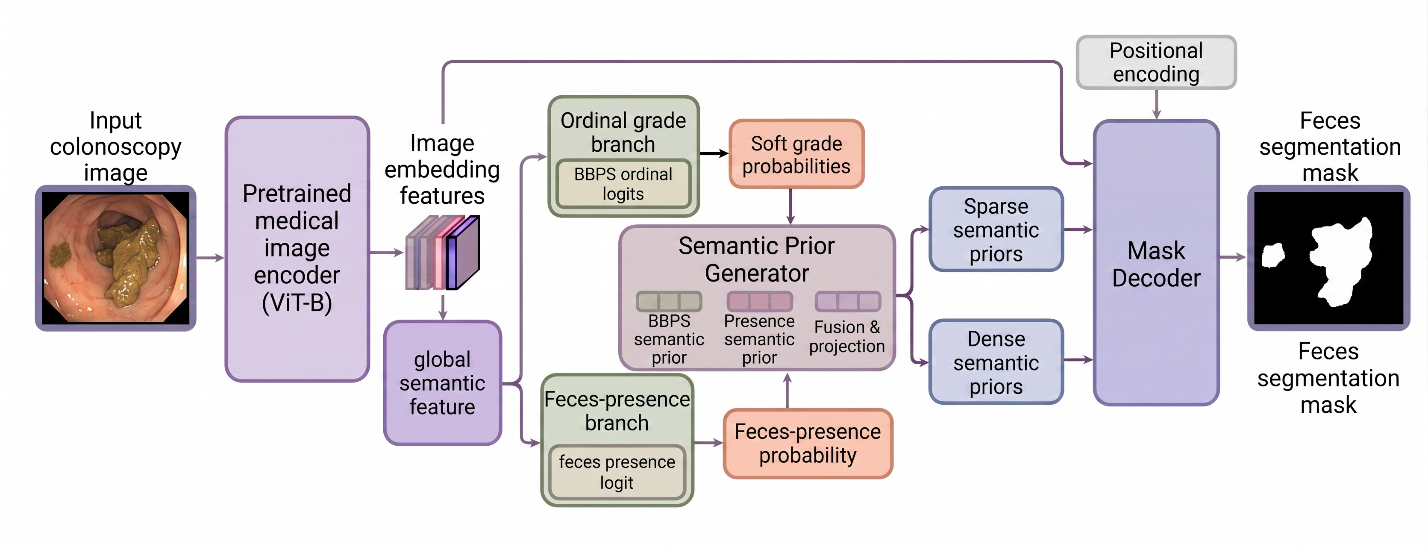}
    \caption{Overall architecture of the proposed BBPS-PriSeg. The input colonoscopy image is first encoded by a pretrained medical image encoder to produce shared image features. Based on these features, an ordinal grade branch and a feces-presence branch generate BBPS cleanliness semantics and feces-presence semantics, respectively. These semantics are then transformed by the semantic prior generator into sparse and dense semantic priors, which condition the mask decoder for automatic fecal segmentation without explicit box prompts during inference.}
    \label{fig:architecture}
\end{figure}

As shown in Fig.~\ref{fig:architecture}, BBPS-PriSeg follows an encoder--decoder architecture guided by cleanliness-related semantic priors, hereafter referred to as semantic priors, for automatic fecal segmentation. Given an input colonoscopy image \(x\), a pretrained medical image encoder first extracts shared image features \(F\). Based on \(F\), the semantic modeling module learns two types of high-level semantics, namely BBPS cleanliness semantics and feces-presence semantics. The semantic prior generation module then transforms these semantics into sparse and dense cleanliness-related semantic priors. These priors are used to guide the subsequent mask decoding process. Finally, the mask decoder integrates the image features and the generated priors to produce the fecal segmentation mask. 

The auxiliary supervision for BBPS cleanliness and feces presence is only used during training. During inference, BBPS-PriSeg requires only the input image and automatically generates the semantic priors to produce the fecal segmentation mask.

\subsubsection{Semantic Prior Construction}

The goal of semantic prior construction is to convert image-level bowel-preparation semantics into decoder-compatible conditioning information for pixel-level fecal segmentation. In BBPS-PriSeg, two complementary semantic cues are modeled: Boston Bowel Preparation Scale (BBPS) cleanliness semantics and feces-presence semantics. The former describes the global degree of bowel cleanliness, whereas the latter indicates whether fecal foreground regions are expected to appear in the image. These two cues are then fused and transformed into sparse and dense semantic priors for mask decoding.

\noindent\textbf{BBPS ordinal semantics.}
Since BBPS grades are naturally ordered, we model BBPS prediction using ordinal learning instead of conventional four-class classification. Given a BBPS grade \(g\in\{0,1,2,3\}\), the corresponding cumulative ordinal target is defined as
\(g=0:[0,0,0]\), \(g=1:[1,0,0]\), \(g=2:[1,1,0]\), and \(g=3:[1,1,1]\).
This encoding reflects the ordered transition from severe contamination to cleaner bowel preparation.

The ordinal branch outputs three logits \(O_0\), \(O_1\), and \(O_2\). They are first converted into a continuous cleanliness score:
\begin{equation}
    s=\sum_{i=0}^{2}\sigma(O_i),
    \label{eq:ordinal_score}
\end{equation}
where \(s\in[0,3]\) represents the predicted position on the BBPS cleanliness axis. To obtain a soft BBPS semantic representation, \(s\) is further converted into a four-dimensional grade distribution according to its distance from the four BBPS grade centers:
\begin{equation}
    p_g(k)=
    \frac{\exp\left(-(s-c_k)^2\right)}
    {\sum_{j=0}^{3}\exp\left(-(s-c_j)^2\right)},
    \quad c_k\in\{0,1,2,3\}.
    \label{eq:soft_grade}
\end{equation}
where \(p_g=[p_g(0),p_g(1),p_g(2),p_g(3)]\) denotes the soft distribution over BBPS grades. Compared with a hard grade prediction, this soft distribution preserves the ordinal relationship between adjacent BBPS grades and better represents transitional cleanliness states. During training, the BBPS annotation is used to supervise \(p_g\) with a cross-entropy loss:
\begin{equation}
    \mathcal{L}_{\mathrm{BBPS}}
    =
    \mathcal{L}_{\mathrm{CE}}(p_g,g),
    \label{eq:bbps_loss}
\end{equation}
where \(g\) denotes the ground-truth BBPS grade and \(\mathcal{L}_{\mathrm{CE}}\) denotes the cross-entropy loss.

\noindent\textbf{Feces-presence semantics.}
BBPS reflects the global cleanliness level but does not directly determine whether a visible fecal foreground region exists in a specific image. Therefore, we introduce an additional feces-presence branch to model foreground existence explicitly. The binary presence label \(h\in\{0,1\}\) is derived from the pixel-wise mask, where \(h=1\) if the ground-truth mask contains foreground pixels and \(h=0\) otherwise. The branch predicts a feces-presence probability \(p_h\), which is supervised by binary cross-entropy:
\begin{equation}
    \mathcal{L}_{\mathrm{FP}}
    =
    \mathcal{L}_{\mathrm{BCE}}(p_h,h),
    \label{eq:fp_loss}
\end{equation}
where \(\mathcal{L}_{\mathrm{BCE}}\) denotes the binary cross-entropy loss. This branch provides a direct image-level constraint on whether the decoder should produce fecal foreground responses, which is particularly useful for suppressing false-positive predictions in clean or nearly clean images.

\noindent\textbf{Semantic fusion.}
The BBPS distribution \(p_g\) and feces-presence probability \(p_h\) are projected into a shared semantic space and fused to obtain a unified semantic representation:
\begin{equation}
    z_g=f_g(p_g), \quad z_h=f_h(p_h),
    \label{eq:semantic_mapping}
\end{equation}
\begin{equation}
    s_{\mathrm{base}}=f_{\mathrm{base}}(z_g+z_h),
    \label{eq:base_semantic}
\end{equation}
where \(f_g(\cdot)\), \(f_h(\cdot)\), and \(f_{\mathrm{base}}(\cdot)\) are lightweight projection layers. The fused representation \(s_{\mathrm{base}}\) summarizes both the global cleanliness state and the foreground-existence tendency, and is used to generate decoder-conditioning priors.

\noindent\textbf{Sparse and dense semantic priors.}
Following the sparse--dense conditioning interface of SAM-based mask decoders, BBPS-PriSeg converts \(s_{\mathrm{base}}\) into two complementary types of priors. The sparse semantic prior is a set of non-spatial conditional tokens:
\begin{equation}
    P_s=\psi_s(s_{\mathrm{base}}), \quad P_s\in\mathbb{R}^{K\times d},
    \label{eq:sparse_prior}
\end{equation}
where \(K=2\) in this study, \(d\) is the decoder embedding dimension, and \(\psi_s(\cdot)\) denotes a lightweight projection network. This prior provides global token-level guidance to the mask decoder. It mainly informs the decoder of the image-level semantic context, such as whether the image is likely to contain fecal residue and whether the overall bowel preparation state is poor or clean.

In contrast, the dense semantic prior is a spatially aligned feature map. It is generated by using \(s_{\mathrm{base}}\) to modulate the image embedding \(F\) through channel-wise scaling and shifting:
\begin{equation}
    [\gamma,\beta]=\psi_d(s_{\mathrm{base}}), \quad
    \widetilde{F}=F\odot(1+\gamma)+\beta, \quad
    P_d=\operatorname{Conv}(\widetilde{F}),
    \label{eq:dense_prior}
\end{equation}
where \(\psi_d(\cdot)\) denotes another lightweight projection network, \(\gamma\) and \(\beta\) are semantic modulation coefficients, \(\odot\) denotes channel-wise multiplication, and \(P_d\) denotes the dense semantic prior. Unlike the sparse prior, \(P_d\) preserves spatial structure and is aligned with the image feature map. It allows global BBPS-related semantics to influence local feature responses, thereby helping the decoder distinguish true fecal regions from visually similar backgrounds.

Therefore, the sparse and dense priors play different but complementary roles. The sparse prior provides image-level semantic control, while the dense prior provides spatially distributed feature modulation. Together, they transform BBPS-related clinical semantics into segmentation-oriented conditioning information for prompt-free fecal mask decoding.

\subsubsection{Prior injection}

After generating the sparse and dense semantic priors, they are injected into the mask decoding process through the prompt-conditioned decoding interface of SAM~\citep{kirillov2023segment}. In SAM-based models, the mask decoder takes image embeddings together with sparse and dense prompt embeddings as inputs to produce segmentation masks. In our framework, the generated semantic priors are used as decoder conditioning inputs following this sparse--dense embedding interface, so that mask prediction can be guided by learned cleanliness-related semantics without requiring manually specified point or box prompts during inference.

Specifically, let \(F\) denote the image embedding extracted by the image encoder. The sparse prior \(P_s\) provides token-level semantic guidance, while the dense prior \(P_d\) provides spatially distributed guidance aligned with the image feature representation. These priors are fed into the mask decoder together with \(F\):
\begin{equation}
    \hat{y}_{\mathrm{seg}} = D_{\mathrm{mask}}(F, P_s, P_d),
    \label{eq:prior_decoder}
\end{equation}
where \(D_{\mathrm{mask}}(\cdot)\) denotes the SAM-based mask decoder and \(\hat{y}_{\mathrm{seg}}\in[0,1]^{H\times W}\) denotes the predicted fecal probability map. During inference, the final binary fecal mask is obtained by applying a threshold to \(\hat{y}_{\mathrm{seg}}\).

\subsubsection{Training Objective}
The framework is optimized using a joint objective that combines the main segmentation loss and two auxiliary semantic supervision losses. The first auxiliary loss is the BBPS ordinal loss, denoted as \(\mathcal{L}_{\mathrm{BBPS}}\), which supervises the ordinal cleanliness prediction defined in Eq.~\ref{eq:bbps_loss}. The second auxiliary loss is the feces-presence loss, denoted as \(\mathcal{L}_{\mathrm{FP}}\), which supervises the image-level feces-presence prediction defined in Eq.~\ref{eq:fp_loss}.

For fecal segmentation, we use a weighted combination of Dice loss and binary cross-entropy loss with logits:

\begin{equation}
    \mathcal{L}_{\mathrm{seg}}
    =
    \lambda_d\mathcal{L}_{\mathrm{Dice}}(\hat{y}_{\mathrm{seg}},y_{\mathrm{seg}})
    +
    (1-\lambda_d)\mathcal{L}_{\mathrm{BCE\text{-}logits}}(o_{\mathrm{seg}},y_{\mathrm{seg}}),
    \label{eq:seg_loss}
\end{equation}
where \(o_{\mathrm{seg}}\) denotes the segmentation logits, \(\hat{y}_{\mathrm{seg}}=\sigma(o_{\mathrm{seg}})\), and \(\lambda_d\) controls the contribution of Dice loss. Dice loss emphasizes foreground overlap, while binary cross-entropy with logits provides pixel-wise classification supervision.

The final training objective is formulated as:
\begin{equation}
    \mathcal{L}
    =
    \mathcal{L}_{\mathrm{seg}}
    +
    \lambda_{\mathrm{BBPS}}\mathcal{L}_{\mathrm{BBPS}}
    +
    \lambda_{\mathrm{FP}}\mathcal{L}_{\mathrm{FP}},
    \label{eq:total_loss}
\end{equation}
where \(\mathcal{L}_{\mathrm{BBPS}}\) and \(\mathcal{L}_{\mathrm{FP}}\) are the BBPS semantic supervision loss and feces-presence supervision loss defined in Eq.~\ref{eq:bbps_loss} and Eq.~\ref{eq:fp_loss}, respectively. The coefficients \(\lambda_{\mathrm{BBPS}}\) and \(\lambda_{\mathrm{FP}}\) control the contributions of the two auxiliary losses.

\subsubsection{Training and Inference}

BBPS-PriSeg is trained in an end-to-end manner. During training, the segmentation branch, BBPS ordinal branch, and feces-presence branch share the same image feature representation and are jointly optimized. The model predicts BBPS cleanliness semantics and feces-presence semantics from the shared features, constructs sparse and dense semantic priors, and uses these priors to guide mask decoding. The overall training objective combines the main segmentation loss, the BBPS ordinal loss, and the feces-presence loss, as defined in Eq.~\ref{eq:total_loss}.

To reduce the negative influence of unstable semantic predictions at the early training stage, we adopt a ground-truth semantic prior warmup strategy. Specifically, during the first several training epochs, the semantic priors are constructed using the ground-truth BBPS label and the ground-truth feces-presence label. After the warmup period, the model switches to semantic priors generated from its own predicted BBPS cleanliness semantics and feces-presence semantics. This strategy stabilizes early joint optimization and encourages the prior generator to learn from reliable semantic conditions before using predicted ones.

During inference, no BBPS label, feces-presence label, or external prompt is required. Given only an input colonoscopy image, BBPS-PriSeg automatically predicts the cleanliness semantics and feces-presence semantics, generates the corresponding semantic priors, and produces the fecal segmentation mask through the prior-guided mask decoder. Therefore, the auxiliary semantic labels are used only for training supervision, while the inference process remains fully automatic.

\subsection{Efficient deployment variant: BBPS-PriSeg-FastMamba}

\begin{figure}[pos=htbp]
    \centering
    \includegraphics[width=0.95\textwidth, height=0.75\textheight,keepaspectratio]{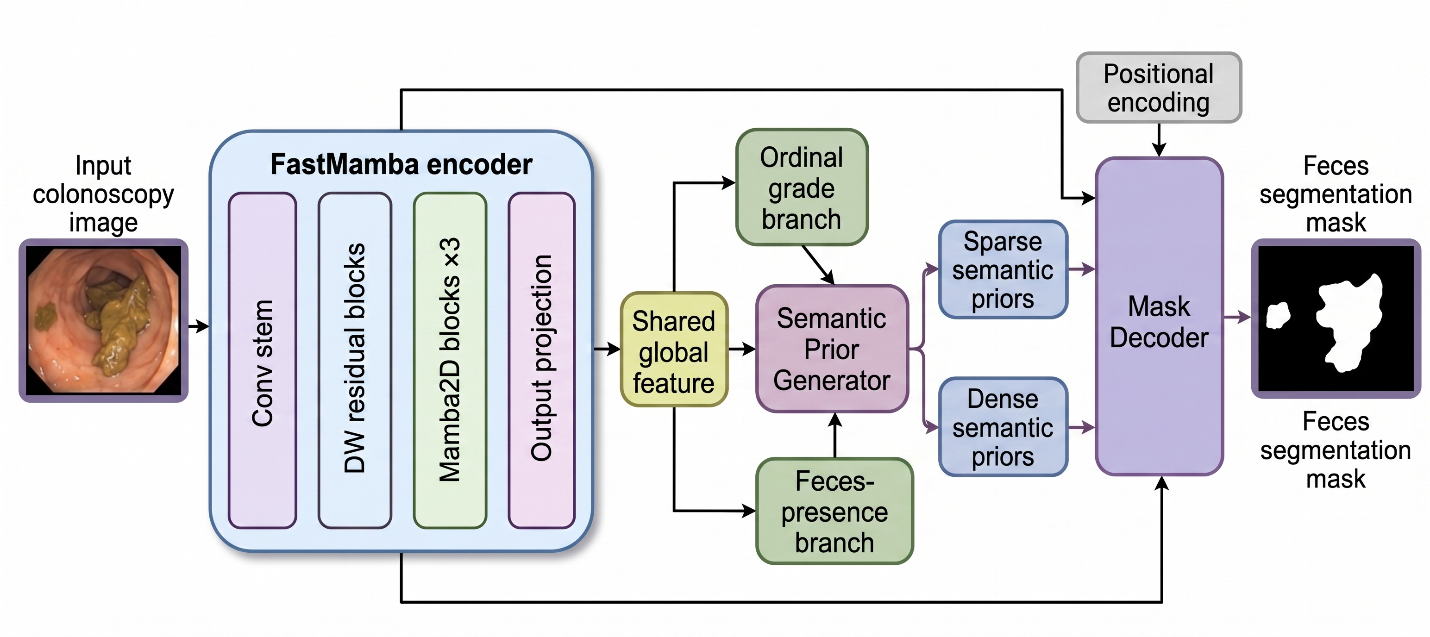}
    \caption{Overall architecture of BBPS-PriSeg-FastMamba. Compared with BBPS-PriSeg, the heavy image encoder is replaced by a lightweight FastMamba encoder, while the BBPS ordinal branch, feces-presence branch, semantic prior generator, and mask decoder are retained for efficient automatic fecal segmentation.}
    \label{fig:fastmamba}
\end{figure}

To improve inference efficiency in practical deployment scenarios, we further develop an efficient variant of BBPS-PriSeg, termed BBPS-PriSeg-FastMamba. As shown in Fig.~\ref{fig:fastmamba}, this variant replaces the heavy pretrained medical image encoder with a lightweight FastMamba encoder, while keeping the remaining semantic prior construction and prior-guided mask decoding pipeline unchanged. The FastMamba encoder consists of a convolutional stem, depthwise separable residual modules, stacked Mamba2D blocks, and an output projection layer. It is designed to produce image features compatible with the BBPS ordinal branch, feces-presence branch, semantic prior generator, and mask decoder. Since this variant only replaces the image feature encoder, the original segmentation loss and auxiliary semantic losses used in BBPS-PriSeg are retained.

To reduce the performance degradation caused by encoder replacement, we adopt a teacher--student training strategy. The original BBPS-PriSeg model is used as a frozen teacher, and BBPS-PriSeg-FastMamba is trained as the student. In addition to the original joint training objective in Eq.~\ref{eq:total_loss}, we introduce a KL-divergence distillation loss to encourage the student to mimic the teacher's segmentation prediction distribution:
\begin{equation}
    \mathcal{L}_{\mathrm{KD}}
    =
    \operatorname{KL}\left(
    \operatorname{Softmax}(o_{\mathrm{seg}}^{T}/\tau)
    \,\|\, 
    \operatorname{Softmax}(o_{\mathrm{seg}}^{S}/\tau)
    \right),
    \label{eq:kd_loss}
\end{equation}
where \(o_{\mathrm{seg}}^{T}\) and \(o_{\mathrm{seg}}^{S}\) denote the segmentation logits from the teacher and student models, respectively, and \(\tau\) is the distillation temperature. The final objective for BBPS-PriSeg-FastMamba is defined as
\begin{equation}
    \mathcal{L}_{\mathrm{FastMamba}}
    =
    \mathcal{L}
    +
    \lambda_{\mathrm{KD}}\mathcal{L}_{\mathrm{KD}},
    \label{eq:fastmamba_loss}
\end{equation}
where \(\mathcal{L}\) is the original joint loss of BBPS-PriSeg and \(\lambda_{\mathrm{KD}}\) controls the contribution of the distillation loss. During inference, only the FastMamba-based student model is used, and no teacher model or external prompt is required.

\section{Experiments}
\subsection{Experimental settings and evaluation metrics}

All experiments were conducted using the same training, validation, and testing split. Each model was trained on the training set, selected according to the validation set, and finally evaluated on the test set. We compared the proposed BBPS-PriSeg with two groups of methods. The first was an internal reference baseline, MedSAM-FB, which used the same MedSAM-initialized encoder and mask decoder as the proposed method but removed the semantic prior modules and used a fixed full-image box as the input condition. The second group included representative segmentation models, including U-Net, DeepLabV3, CE-Net, UNet++, mU-Net, FCBFormer, Polyp-PVT, and ESFPNet. All comparison methods followed the same dataset split, input preprocessing, model selection strategy, and evaluation protocol.

Model performance was evaluated using segmentation metrics, negative-sample false-positive metrics, and auxiliary semantic prediction metrics. For fecal segmentation, we reported Dice similarity coefficient (DSC), Intersection over Union (IoU), and segmentation accuracy (SegAcc) on the entire test set:
\begin{equation}
\begin{aligned}
    \mathrm{DSC} &= \frac{2TP}{2TP+FP+FN}, &
    \mathrm{IoU} &= \frac{TP}{TP+FP+FN}, &
    \mathrm{SegAcc} &= \frac{TP+TN}{TP+TN+FP+FN}.
\end{aligned}
\label{eq:seg_metrics}
\end{equation}
where \(TP\), \(FP\), \(TN\), and \(FN\) denote pixel-level true positives, false positives, true negatives, and false negatives, respectively. Since the test set contains both feces-present and feces-absent images, we also reported positive-sample DSC and positive-sample IoU, denoted as Pos DSC and Pos IoU, using only images with non-empty ground-truth masks. These metrics evaluate segmentation performance when fecal regions are truly present.

To evaluate false-positive predictions on feces-absent images, we reported the false-positive rate (FP Rate) on negative samples. For each negative sample, the predicted foreground area ratio was computed as
\begin{equation}
    r_{\mathrm{fp}}=\frac{|\hat{M}|}{H\times W},
    \label{eq:fp_ratio}
\end{equation}
where \(\hat{M}\) denotes the predicted binary mask, \(|\hat{M}|\) is the number of predicted foreground pixels, and \(H\times W\) is the image size. A negative sample was considered a false-positive case when \(r_{\mathrm{fp}}\) was greater than a predefined threshold \(\tau_{\mathrm{fp}}\). The FP Rate was then calculated as
\begin{equation}
    \mathrm{FP\ Rate}=\frac{N_{\mathrm{fp}}}{N_{\mathrm{neg}}},
    \label{eq:fp_rate}
\end{equation}
where \(N_{\mathrm{fp}}\) is the number of false-positive cases among negative samples and \(N_{\mathrm{neg}}\) is the total number of negative samples. In this study, \(\tau_{\mathrm{fp}}\) was set to 0.001, corresponding to 0.1\% of the image area. Auxiliary metrics for BBPS grade prediction and feces-presence prediction were also used to evaluate the semantic modeling branches, as reported in Section~\ref{sec:bbps_semantic}.

\subsection{Implementation details}

The image encoder, prompt-related modules, and mask decoder were initialized with pretrained MedSAM weights~\citep{ma2024segment}. During training, the prompt encoder was frozen, while all remaining modules were jointly optimized. Colonoscopy images and their Labelme annotation files were parsed to generate binary fecal masks, where fecal regions were labeled as foreground and all other regions as background. Images without fecal annotations were assigned all-zero masks. Input images were resized to \(1024\times1024\), and the corresponding masks were resized to \(256\times256\) to match the decoder output resolution.

The model was optimized using AdamW with a CosineAnnealingLR learning rate scheduler. The initial learning rate, weight decay, and early-stopping patience were set to \(1\times10^{-5}\), 0.01, and 20 epochs, respectively. The loss weights were set to \(\lambda_d=0.4\), \(\lambda_{\mathrm{BBPS}}=0.2\), and \(\lambda_{\mathrm{FP}}=0.1\). Automatic mixed precision (AMP) was enabled during training. All training and inference experiments were performed on a single NVIDIA GeForce RTX 4090 GPU.

For semantic-prior learning, a 10-epoch ground-truth semantic prior warmup was applied to both BBPS grade semantics and feces-presence semantics. During inference, the segmentation probability map was binarized with a threshold of 0.5. To suppress fragmented false positives on clean images, post-processing based on small connected-component removal and a global area-ratio constraint was further applied. The thresholds for \texttt{min\_cc\_area\_ratio} and \texttt{min\_area\_ratio} were set to 0.0002 and 0.0015, respectively. Unless otherwise specified, all main experiments used the same model selection criteria and post-processing parameters.

\subsection{Comparison with baseline and state-of-the-art methods}

To validate the effectiveness of the proposed method, BBPS-PriSeg was compared with several representative segmentation models, including U-Net, DeepLabV3, CE-Net, UNet++, mU-Net, FCBFormer, Polyp-PVT, and ESFPNet. In addition, the internal reference baseline MedSAM-FB, which is most directly related to the proposed research setting, was included. All methods were evaluated on the same test set under the same evaluation protocol. The results are shown in Table~\ref{tab:sota}.

\begin{table}[pos=htbp]
\caption{Quantitative comparison of different methods on the test set.}
\label{tab:sota}
\centering
\resizebox{\textwidth}{!}{%
\begin{tabular}{lcccccc}
\toprule
Models & Overall DSC & Overall IoU & Overall SegAcc & Pos DSC & Pos IoU & FP Rate \\
\midrule
U-Net \citep{ronneberger2015u} & 0.8578 & 0.8133 & 0.9630 & 0.8897 & 0.8299 & 11.76\% \\
DeepLabV3 \citep{chen2017rethinking} & 0.8972 & 0.8515 & 0.9613 & 0.8797 & 0.8187 & 5.00\% \\
CE-Net \citep{gu2019net} & 0.8532 & 0.8074 & 0.9628 & 0.8869 & 0.8254 & 15.69\% \\
UNet++ \citep{zhou2019unet++} & 0.8936 & 0.8496 & 0.9629 & 0.8673 & 0.8082 & 2.94\% \\
mU-Net \citep{seo2019modified} & 0.8448 & 0.7984 & 0.9601 & 0.8756 & 0.8133 & 13.73\% \\
FCBFormer \citep{sanderson2022fcn} & 0.8855 & 0.8060 & 0.9583 & 0.8699 & 0.8060 & 6.86\% \\
Polyp-PVT \citep{dong2021polyp} & 0.8863 & 0.8363 & 0.9572 & 0.8584 & 0.7917 & 2.00\% \\
ESFPNet \citep{chang2023esfpnet} & 0.8921 & 0.8451 & 0.9577 & 0.8719 & 0.8089 & 4.90\% \\
MedSAM-FB & 0.9146 & 0.8713 & 0.9684 & 0.8989 & 0.8406 & 1.96\% \\
BBPS-PriSeg (proposed) & \textbf{0.9256} & \textbf{0.8845} & \textbf{0.9706} & \textbf{0.9068} & \textbf{0.8517} & 1.96\% \\
\bottomrule
\end{tabular}}
\end{table}

As shown in Table~\ref{tab:sota}, BBPS-PriSeg achieved the best performance among all compared methods. Compared with the most directly related MedSAM-FB baseline, BBPS-PriSeg improved the Overall DSC from 91.46\% to 92.56\% and the Overall IoU from 87.13\% to 88.45\%, corresponding to absolute gains of 1.10 and 1.32 percentage points, respectively. The Pos DSC also increased from 89.89\% to 90.68\%, indicating that the improvement was not driven only by feces-absent images, but also reflected better segmentation performance when fecal regions were present. In addition, BBPS-PriSeg maintained the same FP Rate as MedSAM-FB, at 1.96\%, suggesting that the improved segmentation accuracy did not come at the cost of increased false positives on clean images.

Compared with external representative segmentation models, BBPS-PriSeg showed more robust performance across both feces-present and feces-absent images. Most external models mainly rely on local visual appearance and boundary information, which can be unreliable for fecal contamination because of its weak boundaries, irregular shapes, scattered distributions, and visual similarity to mucosal texture or liquid reflections. This may lead to either missed fecal regions or false-positive predictions on clean images. In contrast, BBPS-PriSeg incorporates BBPS cleanliness semantics and feces-presence semantics as global contextual priors, helping the model distinguish true fecal regions from visually similar backgrounds. Quantitatively, the best external Overall DSC was 89.72\%, whereas BBPS-PriSeg achieved 92.56\%. On positive samples, the best external Pos DSC was 88.97\%, while BBPS-PriSeg reached 90.68\%. Meanwhile, BBPS-PriSeg maintained a low FP Rate of 1.96\%, lower than most external models, indicating better stability on feces-absent images.

Overall, BBPS-PriSeg achieved a better balance between fecal region segmentation and false-positive control. The improvement over MedSAM-FB, which used the same MedSAM-initialized encoder and mask decoder, suggests that the proposed cleanliness- and presence-related semantic priors contributed to the performance gain.

\subsection{Validation of BBPS semantic modeling}
\label{sec:bbps_semantic}

To evaluate whether the proposed BBPS semantic modeling strategy learns discriminative global cleanliness representations, we conducted an auxiliary BBPS grade classification experiment. This analysis assessed the ability of the BBPS branch to capture high-level bowel preparation semantics, while the primary objective of the framework remained pixel-level fecal segmentation.

For this purpose, the BBPS grade branch of the proposed framework was compared with several representative image classification models, including DenseNet-121 \citep{huang2017densely}, DPN \citep{chen2017dual}, ShuffleNet \citep{zhang2018shufflenet}, MobileNetV3-Large \citep{howard2019searching}, RexNet \citep{han2020rexnet}, Swin-Tiny \citep{liu2021swin}, ConvNeXt-V2 \citep{woo2023convnext}, and RepVit \citep{wang2024repvit}. To further analyze the effect of ordinal grade modeling itself, we also constructed an internal comparison model named BBPS-OrdinalCls. This model retained the same image encoder and ordinal grade modeling strategy as the proposed framework, but removed the feces-presence branch, semantic prior generation module, and segmentation-related pathway, forming a classification-only baseline for BBPS grade prediction. All models were trained and tested under the same dataset split and experimental conditions. The results are shown in Table~\ref{tab:bbps_cls}.

\begin{table}[pos=htbp]
\caption{Quantitative comparison of different classification models on BBPS grade prediction.}
\label{tab:bbps_cls}
\centering
\resizebox{\textwidth}{!}{%
\begin{tabular}{lccccc}
\toprule
Models & Accuracy & Macro F1 & Kappa & Macro Precision & Macro Recall \\
\midrule
DenseNet-121 \citep{huang2017densely} & 0.8425 & 0.8427 & 0.7900 & 0.8439 & 0.8425 \\
DPN \citep{chen2017dual} & 0.8825 & 0.8815 & 0.8433 & 0.8865 & 0.8825 \\
ShuffleNet \citep{zhang2018shufflenet} & 0.8225 & 0.8196 & 0.7633 & 0.8270 & 0.8225 \\
MobileNetV3-Large \citep{howard2019searching} & 0.8875 & 0.8868 & 0.8500 & 0.8865 & 0.8875 \\
RexNet \citep{han2020rexnet} & 0.8575 & 0.8557 & 0.8100 & 0.8557 & 0.8575 \\
Swin-Tiny \citep{liu2021swin} & 0.8800 & 0.8802 & 0.8400 & 0.8837 & 0.8800 \\
ConvNeXt-V2 \citep{woo2023convnext} & 0.8175 & 0.8171 & 0.7567 & 0.8199 & 0.8175 \\
RepVit \citep{wang2024repvit} & 0.8800 & 0.8797 & 0.8400 & 0.8797 & 0.8800 \\
BBPS-OrdinalCls & 0.8850 & 0.8854 & 0.8467 & 0.8871 & 0.8850 \\
BBPS-PriSeg (proposed) & \textbf{0.8900} & \textbf{0.8893} & \textbf{0.8533} & \textbf{0.8905} & \textbf{0.8900} \\
\bottomrule
\end{tabular}}
\end{table}

As shown in Table~\ref{tab:bbps_cls}, BBPS-PriSeg achieved the best overall BBPS grade prediction performance among all compared methods. It slightly outperformed the strongest external classifier, MobileNetV3-Large, across Accuracy, Macro F1, and Kappa, indicating that the BBPS branch can learn discriminative cleanliness-related representations while being jointly optimized with the fecal segmentation task. More importantly, the learned intermediate representation \(p_g\) has a clear practical interpretation: it represents the image-level cleanliness status along the BBPS scale, which is physically related to the amount of residual fecal material in the colonoscopy image. Therefore, \(p_g\) is not merely an abstract latent embedding, but a clinically meaningful semantic prior that links global bowel preparation quality with local fecal region segmentation.

Compared with the internal classification-only baseline BBPS-OrdinalCls, the complete BBPS-PriSeg also achieved slightly better BBPS prediction performance. BBPS-OrdinalCls obtained an Accuracy of 88.50\%, a Macro F1 of 88.54\%, and a Kappa value of 0.8467, whereas BBPS-PriSeg increased these values to 89.00\%, 88.93\%, and 0.8533, respectively. This result suggests that incorporating the BBPS branch into the joint segmentation framework did not compromise its grade discrimination ability. More importantly, the pixel-level fecal segmentation supervision provided fine-grained information about the location and extent of residual fecal material, which in turn helped the model learn a more reliable global cleanliness representation. This finding indicates that fecal segmentation is not only useful for local contamination analysis, but can also provide complementary supervision for BBPS-based bowel preparation assessment, which has direct clinical relevance.

% Overall, the results in Table~\ref{tab:bbps_cls} demonstrate that the proposed ordinal BBPS modeling strategy can effectively learn high-level cleanliness semantics related to bowel preparation quality. More importantly, the complete BBPS-PriSeg achieved improved BBPS prediction performance while also enhancing the main segmentation task, indicating that the semantic branch is not merely an unrelated auxiliary supervision component, but provides reliable input for subsequent semantic prior generation.

\subsection{Ablation study}

To analyze the contribution of each component, we conducted a progressive ablation study while keeping the dataset split, training strategy, and testing protocol unchanged. Specifically, we sequentially evaluated the basic backbone, the addition of BBPS ordinal grade modeling, the addition of the feces-presence branch, the simultaneous integration of both semantic branches, and the complete model with semantic prior generation. The results are shown in Table~\ref{tab:ablation}.

\begin{table}[pos=htbp]
\caption{Ablation results of progressive component integration on the test set. Ord., ordinal grade modeling; Pres., feces-presence branch; Prior, semantic prior generation.}
\label{tab:ablation}
\centering
\resizebox{\textwidth}{!}{%
\begin{tabular}{lcccccccc}
\toprule
Configuration & Ord. & Pres. & Prior & Overall DSC & Overall IoU & Overall SegAcc & Pos DSC & Pos IoU \\
\midrule
Backbone & \xmark & \xmark & \xmark & 0.9088 & 0.8666 & 0.9670 & 0.8910 & 0.8343 \\
+ Ordinal & \cmark & \xmark & \xmark & 0.9167 & 0.8743 & 0.9684 & 0.8983 & 0.8413 \\
+ Presence & \xmark & \cmark & \xmark & 0.9127 & 0.8727 & 0.9692 & 0.8996 & 0.8459 \\
+ Ordinal + Presence & \cmark & \cmark & \xmark & 0.9202 & 0.8797 & 0.9701 & 0.9063 & \textbf{0.8520} \\
+ Prior (BBPS-PriSeg) & \cmark & \cmark & \cmark & \textbf{0.9256} & \textbf{0.8845} & \textbf{0.9706} & \textbf{0.9068} & 0.8517 \\
\bottomrule
\end{tabular}}
\end{table}

% As shown in Table~\ref{tab:ablation}, introducing either BBPS ordinal grade modeling or the feces-presence branch improved model performance. Compared with the basic backbone, adding ordinal grade modeling increased the Overall DSC from 0.9088 to 0.9167 and the Overall IoU from 0.8666 to 0.8743. Adding the feces-presence branch increased the Overall DSC to 0.9127 and the Pos DSC from 0.8910 to 0.8996. These results indicate that BBPS cleanliness semantics and feces-presence semantics provide useful auxiliary information from different perspectives.

To analyze the contribution of each component, we conducted a progressive ablation study while keeping the dataset split, training strategy, and testing protocol unchanged. As shown in Table~\ref{tab:ablation}, ``Ord.'' denotes the BBPS ordinal branch, ``Pres.'' denotes the feces-presence branch, and ``Prior'' denotes whether the learned semantic representations are converted into semantic priors and injected into the mask decoder. Therefore, a model with ``Ord.'' or ``Pres.'' checked but ``Prior'' unchecked uses the corresponding semantic branch only as an auxiliary supervision task. In this case, the semantic labels help optimize the shared image representation, but they do not directly condition the mask decoding process. In contrast, the complete BBPS-PriSeg model enables the ``Prior'' module, where the learned BBPS cleanliness semantics and feces-presence semantics are transformed into decoder priors to guide fecal mask prediction. This design allows the ablation study to distinguish the effect of auxiliary semantic supervision from the effect of prior-guided decoding.

% When ordinal grade modeling and feces-presence modeling were introduced simultaneously, the model performance further improved. The Overall DSC reached 0.9202 and the Pos DSC reached 0.9063, both higher than those obtained by using either semantic branch alone. This suggests that the two types of semantic information are complementary: BBPS grade modeling provides global cleanliness status, while the feces-presence branch directly constrains whether foreground regions should be predicted.

% After semantic prior generation was further introduced, the complete BBPS-PriSeg achieved the best overall performance. Compared with the setting that used both ordinal grade modeling and feces-presence modeling but did not use semantic priors, the complete model improved the Overall DSC from 0.9202 to 0.9256, the Overall IoU from 0.8797 to 0.8845, and the Overall SegAcc from 0.9701 to 0.9706. The Pos DSC also slightly increased from 0.9063 to 0.9068. It should be noted that the Pos IoU of the complete model was 0.8517, slightly lower than the 0.8520 obtained without semantic prior generation. However, the difference was only 0.0003 and may reflect minor metric fluctuation caused by sample-level averaging, boundary details, or small-region predictions. Considering that the complete model achieved better results in Overall DSC, Overall IoU, Overall SegAcc, and Pos DSC, this small difference does not indicate a degradation of positive-sample segmentation ability.

The ablation results provide three main observations. First, introducing both ordinal grade modeling and feces-presence modeling led to better performance than using either branch alone. The Overall DSC reached 92.02\% and the Pos DSC reached 90.63\%, suggesting that BBPS cleanliness semantics and feces-presence semantics are complementary. The former provides global bowel cleanliness information, while the latter directly constrains whether fecal foreground regions should be predicted.

Second, enabling semantic prior generation further improved the overall performance. Compared with the variant using both semantic branches without prior injection, the complete BBPS-PriSeg improved the Overall DSC from 92.02\% to 92.56\%, the Overall IoU from 87.97\% to 88.45\%, and the Overall SegAcc from 97.01\% to 97.06\%, corresponding to gains of 0.54, 0.48, and 0.05 percentage points, respectively. This indicates that the learned semantics are more effective when they are explicitly converted into priors and injected into the mask decoder, rather than being used only as auxiliary supervision.

Finally, although the Pos IoU slightly decreased from 85.20\% to 85.17\% after prior injection, the difference was only 0.03 percentage points. This marginal change may reflect minor fluctuations in sample-level averaging, boundary prediction, or small-region segmentation, rather than a meaningful degradation. Since the complete model achieved better Overall DSC, Overall IoU, Overall SegAcc, and Pos DSC, it still demonstrated the best overall balance among the ablation settings.

% Overall, the ablation results demonstrate that the performance improvement of BBPS-PriSeg is not caused by a single component, but by the progressive collaboration of BBPS ordinal grade modeling, feces-presence modeling, and semantic prior generation. By explicitly converting global cleanliness semantics and foreground existence semantics into segmentation-oriented conditional priors, the proposed framework improves overall fecal segmentation performance.

\subsection{Analysis of low-cost pseudo-BBPS supervision}
\label{sec:pseudo_bbps}

Although BBPS-PriSeg uses expert-annotated BBPS labels only during training, obtaining clinically reliable BBPS annotations still requires endoscopic expertise. To further investigate whether low-cost automatically generated cleanliness labels can serve as weak semantic supervision, we conducted an additional experiment using pseudo-BBPS labels generated by a vision-language model. Specifically, each colonoscopy image was provided to Qwen2.5-VL-7B-Instruct, and the model was prompted to assign a pseudo-BBPS grade from 0 to 3 according to the visible amount of fecal residue, opaque fluid, staining, and mucosal visibility. The generated pseudo-BBPS labels were used to replace expert BBPS labels during training, while the pixel-wise fecal masks and mask-derived feces-presence labels were kept unchanged. During inference, no BBPS label, pseudo-BBPS label, or external prompt was used.

\begin{table}[pos=htbp]
\caption{Effect of expert BBPS labels and VLM-generated pseudo-BBPS labels on fecal segmentation.}
\label{tab:pseudo_bbps}
\centering
\resizebox{\textwidth}{!}{%
\begin{tabular}{llcccccc}
\toprule
Method & BBPS supervision & Overall DSC & Overall IoU & Overall SegAcc & Pos DSC & Pos IoU & FP Rate \\
\midrule
MedSAM-FB & None & 0.9146 & 0.8713 & 0.9684 & 0.8989 & 0.8406 & 1.96\% \\
BBPS-PriSeg & VLM pseudo-BBPS & 0.9136 & 0.8703 & 0.9685 & 0.8974 & 0.8394 & 3.92\% \\
BBPS-PriSeg & Expert BBPS & \textbf{0.9256} & \textbf{0.8845} & \textbf{0.9706} & \textbf{0.9068} & \textbf{0.8517} & \textbf{1.96\%} \\
\bottomrule
\end{tabular}}
\end{table}

As shown in Table~\ref{tab:pseudo_bbps}, replacing expert BBPS labels with VLM-generated pseudo-BBPS labels led to a clear performance decrease. Compared with the expert-supervised BBPS-PriSeg, the pseudo-BBPS variant decreased the Overall DSC from 92.56\% to 91.36\% and the Pos DSC from 90.68\% to 89.74\%. In addition, the FP Rate on negative samples increased from 1.96\% to 3.92\%. The pseudo-BBPS variant also did not outperform the MedSAM-FB baseline.

These results indicate that although a vision-language model can provide coarse cleanliness-related labels at a lower annotation cost, such pseudo labels are still insufficient to replace clinically reliable expert BBPS annotations in the current setting. Since BBPS-PriSeg converts image-level cleanliness semantics into decoder-conditioning priors, inaccurate or inconsistent BBPS labels may weaken the learned semantic representation and reduce the effectiveness of prior-guided mask decoding. Therefore, expert BBPS annotations remain important for constructing reliable segmentation-oriented semantic priors.

\subsection{Performance analysis across BBPS cleanliness grades}

\begin{figure}[pos=htbp]
    \centering
    \includegraphics[width=0.74\textwidth, height=0.75\textheight,keepaspectratio]{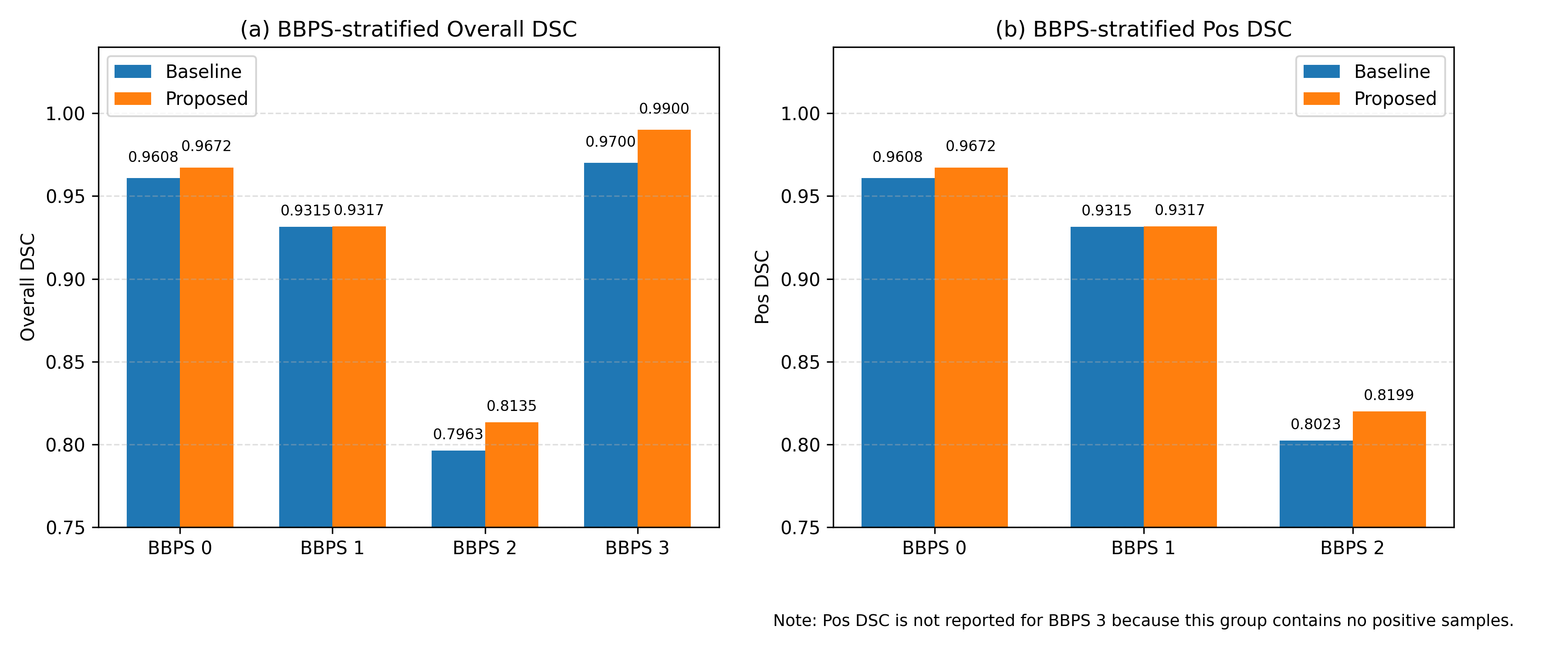}
    \caption{BBPS-stratified performance comparison between MedSAM-FB and BBPS-PriSeg on the test set. (a) Overall DSC. (b) Pos DSC; BBPS 3 has no positive samples.}
    \label{fig:bbps_stratified}
\end{figure}

To further analyze the performance of the proposed method under different cleanliness levels, we grouped the test samples according to BBPS grade and compared MedSAM-FB with BBPS-PriSeg. The results are shown in Fig.~\ref{fig:bbps_stratified}. This experiment was designed to evaluate the effect of BBPS-related semantic priors under different bowel preparation conditions.

As shown in Fig.~\ref{fig:bbps_stratified}(a), BBPS-PriSeg achieved Overall DSC values no lower than those of MedSAM-FB across all BBPS grades. The improvements were limited in BBPS 0 and BBPS 1, where fecal contamination was relatively obvious and local visual cues were more sufficient for segmentation. In contrast, the improvement was more pronounced in BBPS 2, with Overall DSC increasing from 79.63\% to 81.35\%. This result is consistent with the design of the BBPS ordinal branch. For mildly contaminated images, fecal regions are often small, weakly bounded, and visually similar to background mucosal texture. In such cases, the BBPS-derived cleanliness prior provides global contextual guidance that helps the decoder interpret ambiguous local regions more reliably.

The positive-sample results in Fig.~\ref{fig:bbps_stratified}(b) showed a similar pattern. In BBPS 2, Pos DSC increased from 80.23\% to 81.99\%, corresponding to an absolute gain of 1.76 percentage points. Since Pos DSC is calculated only on images with true fecal regions, this improvement indicates that the proposed priors can enhance foreground recovery and region localization under mild-contamination conditions. This improvement is mainly attributed to the prior injection module, which converts the learned BBPS cleanliness semantics and feces-presence semantics into decoder-conditioning priors rather than using them only as auxiliary classification supervision. Therefore, the semantic information directly participates in mask decoding and helps refine uncertain fecal boundaries.

For BBPS 3, the samples were mainly clean images without fecal regions. Therefore, the Overall DSC in this group mainly reflects background stability rather than foreground segmentation ability. BBPS-PriSeg improved the Overall DSC from 97.00\% to 99.00\%, indicating better suppression of meaningless foreground predictions on clean images. This effect is closely related to the feces-presence branch, which provides image-level foreground-existence awareness. When the model predicts a low probability of feces presence, the generated semantic prior can constrain the decoder and reduce scattered false-positive regions in clean images. Since no positive samples were present in the BBPS 3 group, Pos DSC was not reported for this grade.

Overall, the performance analysis across BBPS cleanliness grades shows that BBPS-PriSeg is particularly beneficial for mildly contaminated BBPS 2 images and clean BBPS 3 images, supporting its ability to handle ambiguous fecal regions and suppress false-positive predictions.

\subsection{Qualitative comparison}

\begin{figure}[pos=htbp]
    \centering
    \includegraphics[width=0.62\textwidth, height=0.75\textheight,keepaspectratio]{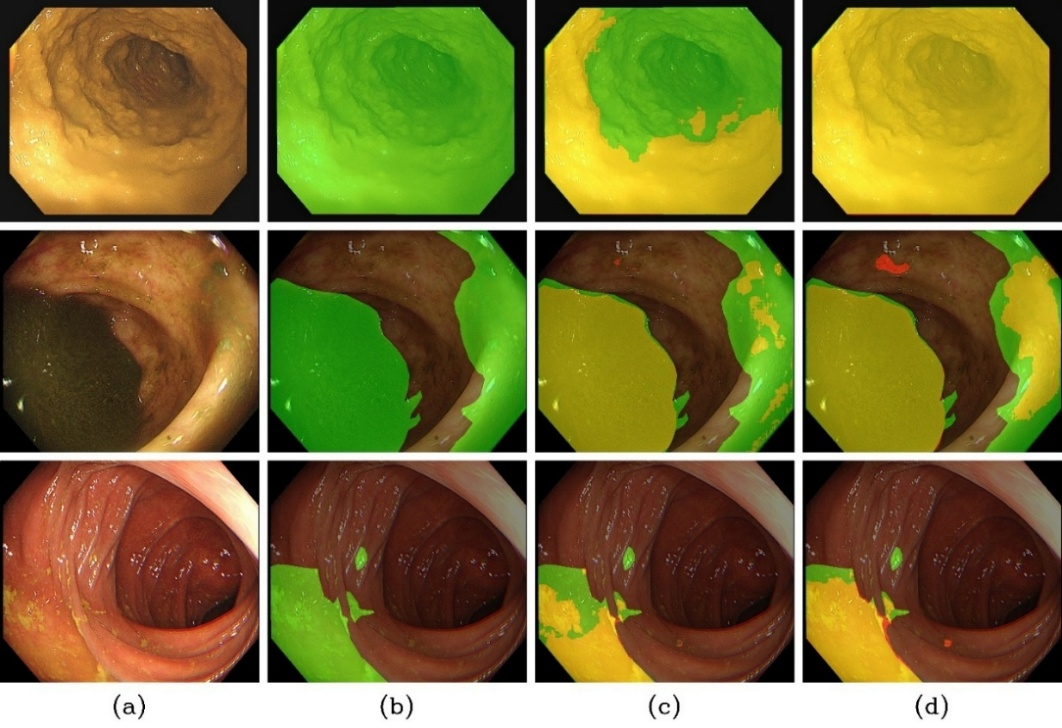}
    \caption{Visualization comparison of easy positive cases. From left to right: (a) original image, (b) ground truth, (c) MedSAM-FB, (d) BBPS-PriSeg (proposed). Green, red and yellow represent the GT, prediction and their overlapping regions, respectively.}
    \label{fig:easy}
\end{figure}

\begin{figure}[pos=htbp]
    \centering
    \includegraphics[width=0.62\textwidth, height=0.75\textheight,keepaspectratio]{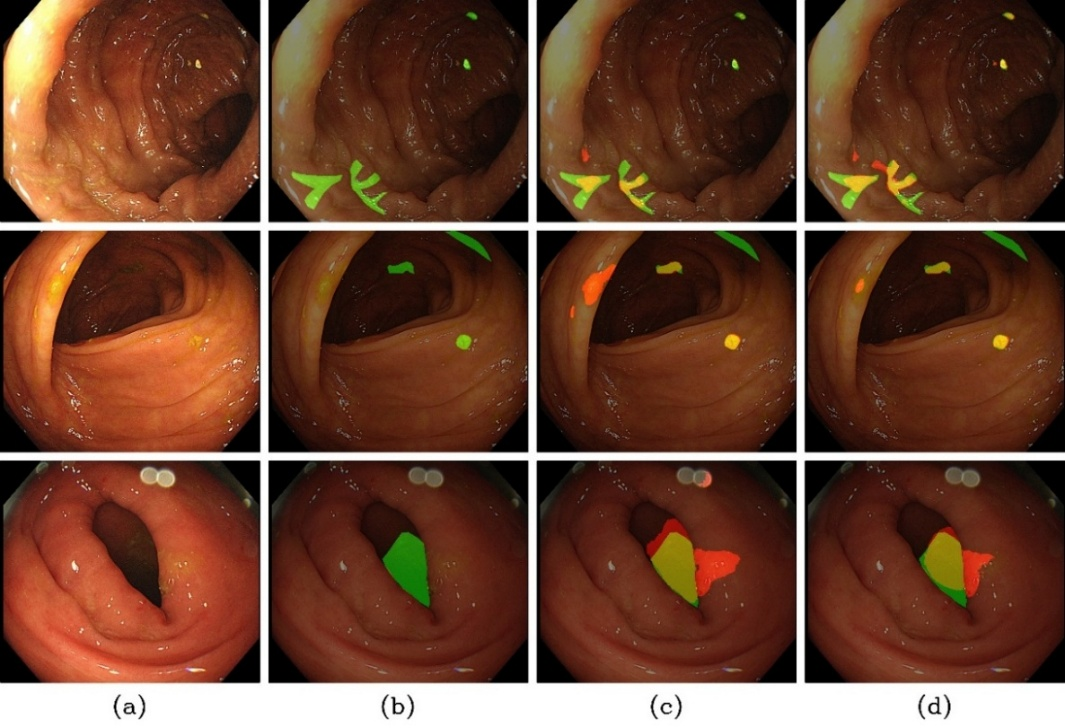}
    \caption{Visualization comparison of hard positive cases. From left to right: (a) original image, (b) ground truth, (c) MedSAM-FB, (d) BBPS-PriSeg (proposed). Green, red and yellow represent the GT, prediction and their overlapping regions, respectively.}
    \label{fig:hard}
\end{figure}

\begin{figure}[pos=htbp]
    \centering
    \includegraphics[width=0.62\textwidth, height=0.75\textheight,keepaspectratio]{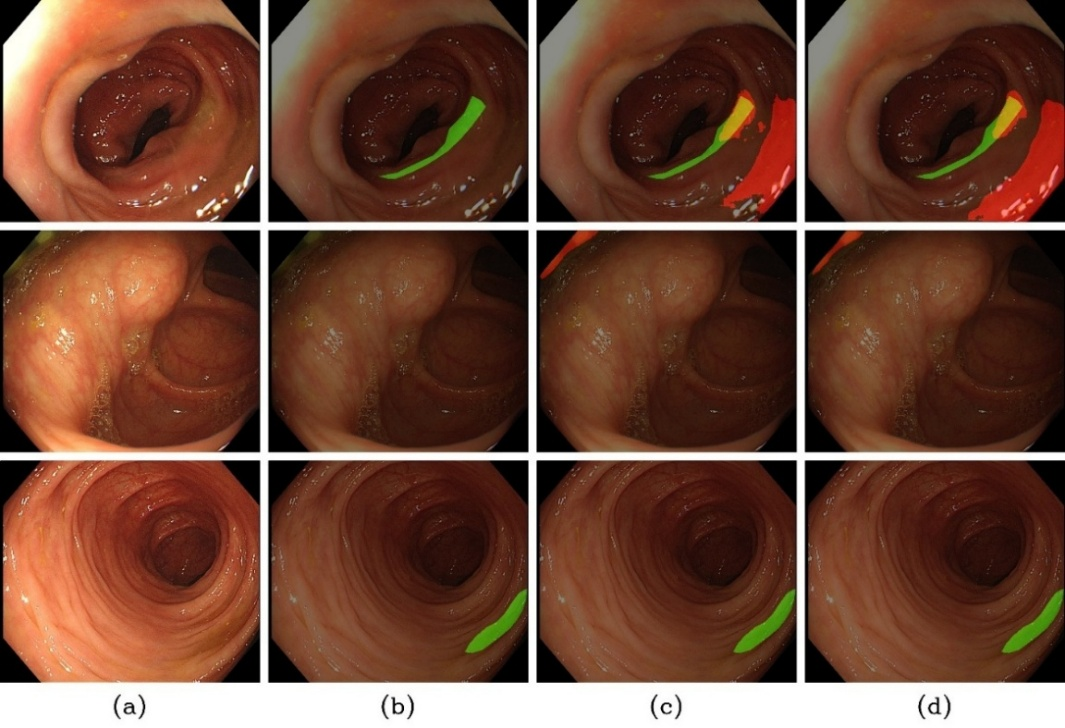}
    \caption{Visualization comparison of failure cases. From left to right: (a) original image, (b) ground truth, (c) MedSAM-FB, (d) BBPS-PriSeg (proposed). Green, red and yellow represent the GT, prediction and their overlapping regions, respectively.}
    \label{fig:failure}
\end{figure}

To further examine the prediction behavior of BBPS-PriSeg, we visualized representative fecal segmentation results under different difficulty levels, including easy positive cases, hard positive cases, and failure cases, as shown in Figs.~\ref{fig:easy}--\ref{fig:failure}. In each figure, column (a) shows the original colonoscopy image, column (b) shows the ground-truth annotation, column (c) shows the prediction of MedSAM-FB, and column (d) shows the prediction of BBPS-PriSeg. These qualitative results provide visual evidence for comparing region completeness, boundary recovery, and background suppression between the baseline and the proposed method.

For the easy positive cases shown in Fig.~\ref{fig:easy}, fecal regions usually occupy relatively large areas and show clear visual contrast with the surrounding background. Both methods can generally identify the main foreground regions. However, the proposed method usually produces smoother contours and more complete region coverage, whereas MedSAM-FB shows slight local fragmentation or boundary expansion in some samples.

The hard positive cases shown in Fig.~\ref{fig:hard} better illustrate the advantages of the proposed method. In these samples, fecal regions are usually smaller, have weaker boundaries, or are visually more similar to background mucosal texture, making them more susceptible to background confusion. Under these conditions, MedSAM-FB is more likely to produce local over-expansion or background false positives, whereas BBPS-PriSeg shows better foreground coverage and fewer pseudo-foreground responses in several difficult samples.

The failure cases shown in Fig.~\ref{fig:failure} further demonstrate the limitations of both methods under highly challenging scenarios, such as extremely small residual regions, elongated strip-like targets, weak-boundary regions, or strong reflection interference. In these cases, both methods may still produce false segmentation or missed detection. Although the proposed method is relatively more stable in some samples, these failure cases indicate that robust automatic fecal segmentation in complex colonoscopy scenes remains challenging.

\subsection{Efficiency analysis}

\begin{table}[pos=htbp]
\caption{Efficiency comparison of MedSAM-FB, the proposed BBPS-PriSeg, and BBPS-PriSeg-FastMamba on the same RTX 4090 with batch size 2, warmup 20, and $1024\times1024$ input resolution.}
\label{tab:efficiency}
\centering
\resizebox{\textwidth}{!}{%
\begin{tabular}{lcccccc}
\toprule
Method & Parameters (M) & ms/image & FPS & Overall DSC & Pos DSC & FP Rate \\
\midrule
MedSAM-FB & 93.735 & 38.81 & 25.77 & 0.9146 & 0.8989 & 1.96\% \\
BBPS-PriSeg (proposed) & 94.88 & 39.05 & 25.61 & \textbf{0.9256} & \textbf{0.9068} & 1.96\% \\
BBPS-PriSeg-FastMamba & \textbf{8.55} & \textbf{5.16} & \textbf{193.80} & 0.9033 & 0.8769 & 1.96\% \\
\bottomrule
\end{tabular}}
\end{table}

As shown in Table~\ref{tab:efficiency}, BBPS-PriSeg improves segmentation performance with a marginal change in computational cost compared with MedSAM-FB. Specifically, the number of parameters increases slightly from 93.735M to 94.88M, while the Overall DSC improves from 91.46\% to 92.56\% and the Pos DSC improves from 89.89\% to 90.68\%. In terms of efficiency, BBPS-PriSeg shows a comparable inference latency to MedSAM-FB (39.05 ms/image vs. 38.81 ms/image), resulting in a similar FPS (25.61 vs. 25.77). These results indicate that the proposed semantic prior modules introduce only limited computational overhead while improving segmentation performance.

BBPS-PriSeg-FastMamba shows a clear efficiency advantage. Compared with BBPS-PriSeg, it reduces the number of parameters from 94.88M to 8.55M and significantly decreases the inference latency from 39.05 ms/image to 5.16 ms/image, corresponding to a substantial increase in FPS (25.61 vs. 193.80). This efficiency gain is accompanied by a moderate decrease in segmentation accuracy, with the Overall DSC decreasing from 92.56\% to 90.33\% and the Pos DSC decreasing from 90.68\% to 87.69\%. Notably, the FP Rate remains 1.96\% across all methods, indicating that the lightweight design does not increase false-positive predictions on negative samples.

\subsubsection{Effect of teacher--student distillation on the efficient variant}

\begin{table}[pos=htbp]
\caption{Effect of teacher--student distillation on BBPS-PriSeg-FastMamba on the test set.}
\label{tab:ts_distill}
\centering
\resizebox{\textwidth}{!}{%
\begin{tabular}{lcccccc}
\toprule
Method & Overall DSC & Overall IoU & Overall SegAcc & Pos DSC & Pos IoU & FP Rate \\
\midrule
Without teacher--student distillation & 0.8908 & 0.8447 & 0.9600 & 0.8668 & 0.8049 & 3.92\% \\
With teacher--student distillation & \textbf{0.9033} & \textbf{0.8570} & \textbf{0.9614} & \textbf{0.8769} & \textbf{0.8148} & \textbf{1.96\%} \\
\bottomrule
\end{tabular}}
\end{table}

To evaluate the contribution of teacher--student distillation to BBPS-PriSeg-FastMamba, we compared the lightweight deployment variant BBPS-PriSeg-FastMamba trained with and without distillation, as reported in Table~\ref{tab:ts_distill}. The distillation strategy analyzed here was used only for training the lightweight student model, with the aim of alleviating the performance degradation caused by replacing the original image encoder with the FastMamba encoder. This setting is distinct from prior distillation strategies that directly constrain semantic-prior representations.

As shown in Table~\ref{tab:ts_distill}, teacher--student distillation improved the segmentation performance of BBPS-PriSeg-FastMamba, with gains in both Overall DSC and Pos DSC. The reduced FP Rate further indicates better suppression of false positives in negative samples. Since distillation is used only during training, these improvements do not introduce additional inference cost in the deployed FastMamba student model.

\subsection{Statistical analysis}

\begin{table}[pos=htbp]
\caption{Statistical significance analysis between MedSAM-FB and the proposed BBPS-PriSeg on the test set.}
\label{tab:stats}
\centering
\resizebox{\textwidth}{!}{%
\begin{tabular}{lccclcc}
\toprule
Metric & Baseline & Proposed & $\Delta$ & Statistical test & $p$-value & Significant \\
\midrule
Overall DSC & 0.9146 & 0.9256 & 0.0110 & Wilcoxon signed-rank ($n=400$) & 0.00048 & Yes \\
Overall IoU & 0.8713 & 0.8845 & 0.0132 & Wilcoxon signed-rank ($n=400$) & 0.00038 & Yes \\
Pos DSC & 0.8989 & 0.9068 & 0.0079 & Wilcoxon signed-rank ($n=298$) & 0.00089 & Yes \\
Pos IoU & 0.8406 & 0.8517 & 0.0111 & Wilcoxon signed-rank ($n=298$) & 0.00070 & Yes \\
% FP Rate & 1.96\% & 1.96\% & 0.00\% & McNemar ($n=102$) & 1.00 & No \\
\bottomrule
\end{tabular}}
\end{table}

To assess whether the performance differences between BBPS-PriSeg and MedSAM-FB are statistically significant, we performed paired significance tests on the test set. Case-level DSC and IoU were computed for each image. The Wilcoxon signed-rank test, a non-parametric paired statistical test, was used to evaluate whether the performance differences between two methods are statistically significant. The corresponding p-values indicate the probability that the observed differences arise under the null hypothesis of no performance difference. The Wilcoxon test was applied to Overall DSC, Overall IoU, Pos DSC, and Pos IoU \citep{wilcoxon1945individual}. The results are reported in Table~\ref{tab:stats}.

As shown in Table~\ref{tab:stats}, BBPS-PriSeg achieves statistically significant improvements across all overlap-based metrics under paired Wilcoxon signed-rank testing. All p-values are below 0.001, indicating that the observed differences are highly unlikely to occur under the null hypothesis of no performance difference.

These results indicate a statistically significant shift in the paired performance distributions across the test set, supporting the robustness of the observed aggregate improvements.

\section{Limitations and Future Work}

Although the proposed method achieved stable performance in automatic fecal segmentation, this study still has several limitations.

First, the current dataset size remains limited. Although the dataset contains balanced BBPS grade labels and pixel-wise fecal region annotations, and is sufficient to support the research setting of this study, it may still be insufficient to fully cover more complex appearance variations and rare difficult patterns from the perspective of medical image deep learning, where dataset diversity and external validation are widely recognized as key prerequisites for clinical translation \citep{kelly2019key,topol2019high}.

Second, this study is mainly based on static colonoscopy images and does not explicitly exploit temporal continuity in colonoscopy videos. In real colonoscopy examinations, images are usually acquired as continuous videos, and adjacent frames contain strong contextual correlations. The current method still processes each frame independently. Therefore, the model may still be affected by single-frame instability when dealing with transient reflections, local blur, or extremely small residual regions.

Third, the BBPS-stratified analysis and failure cases indicate that BBPS 2 remains the most challenging scenario. In this group, fecal regions are often smaller, have weaker boundaries, and are more easily confused with background mucosal texture. This suggests that the current framework still has room for improvement in mildly contaminated cases and small-residue segmentation.

Fourth, the proposed method currently relies mainly on two types of high-level priors: BBPS cleanliness semantics and feces-presence semantics. For extremely difficult samples, such as elongated strip-like targets, marginal contamination near image boundaries, or strong reflection interference, these two global semantic cues may still be insufficient to fully characterize local structural details and boundary differences.

In addition, the pseudo-BBPS experiment suggests that automatically generated cleanliness labels from a vision-language model are not yet sufficient to replace expert BBPS annotations, indicating that the quality of semantic supervision remains an important factor for BBPS-guided fecal segmentation.

Finally, the dataset used in this study was collected from a single medical center, and external independent test sets or multi-center validation data have not yet been included. Although all images and video frames were anonymized, and the experiments were conducted using a fixed dataset split and unified evaluation protocol, the generalization ability of the proposed model across different medical centers, endoscopy devices, imaging conditions, and broader patient populations still requires further evaluation. In addition to technical generalization, practical colonoscopy AI deployment also requires evidence related to clinical benefit, cost-effectiveness, workflow integration, and trustworthy use \citep{mori2023benefits}. Future work will include multi-center data and external test sets to further validate the robustness and generalizability of the proposed method in real clinical colonoscopy analysis scenarios.

\subsection{Future Work}

Based on the current findings, future work can be extended in several directions.

First, the dataset can be further expanded by incorporating colonoscopy images from multiple centers and different endoscopy devices. This would allow a more systematic evaluation of the proposed method under diverse imaging conditions and data distributions.

Second, the current static-frame-based framework can be extended to video-level analysis. Incorporating cross-frame feature propagation, temporal consistency constraints, or lightweight temporal modeling modules may help reduce single-frame false positives and improve the stable recognition of small residual regions and weak-boundary targets.

Third, future studies may explore richer prior representations beyond the current BBPS cleanliness semantics and feces-presence semantics. For example, fine-grained local structural priors, boundary constraints, or candidate-region information may further enhance the model's ability to represent complex foreground morphology and weak-boundary regions.

Finally, the proposed automatic fecal segmentation module can be integrated into a more comprehensive colonoscopy image quality assessment system. For example, it may be combined with BBPS grade prediction, visible mucosal area analysis, image usability screening, and preprocessing for downstream lesion detection, thereby forming an integrated framework for clinical decision-support applications.

\section{Conclusion}

This study investigated automatic fecal segmentation in colonoscopy images and proposed BBPS-PriSeg, a deployment-oriented segmentation framework guided by BBPS cleanliness semantics and feces-presence semantics. Unlike existing approaches that mainly treat BBPS as an image-level cleanliness scoring target, the proposed method reformulates BBPS-related clinical knowledge as a global semantic prior for pixel-level fecal segmentation. By generating sparse and dense semantic priors, BBPS-PriSeg conditions the mask decoding process and enables automatic fecal region segmentation without relying on explicit box prompts during inference.

Experimental results showed that BBPS-PriSeg outperformed the MedSAM-based full-image box baseline in both overall segmentation performance and positive-sample segmentation quality. Specifically, the proposed method improved the Overall DSC from 91.46\% to 92.56\% and the Pos DSC from 89.89\% to 90.68\%, while maintaining the same negative-sample FP Rate of 1.96\%. Further ablation studies, BBPS-stratified analysis, efficiency evaluation, and statistical significance testing demonstrated that BBPS cleanliness semantics, feces-presence semantics, and semantic prior generation jointly contributed to the improved segmentation performance.

Overall, these findings suggest that clinically interpretable bowel preparation knowledge can be effectively converted into segmentation-oriented conditional priors for automatic colonoscopy image analysis. The proposed BBPS-PriSeg may provide useful technical support for colonoscopy image quality control, bowel preparation assessment, invalid-frame filtering, and preprocessing for downstream computer-aided diagnosis. Future work will focus on multi-center validation, video-level temporal modeling, and the integration of richer local structural priors to further improve the robustness and generalizability of the framework in practical colonoscopy analysis scenarios.

\section*{Ethics approval and consent to participate}

This study was reviewed and approved by the Ethics Committee of Huadong Hospital, with the approval number 20240138. Because this study used a retrospective design and all data were anonymized, the requirement for informed consent was waived by the ethics committee. The study protocol was registered at ClinicalTrials.gov under the registration number NCT07150130.

\section*{Acknowledgements}

The authors thank the clinical staff of the Department of Gastrointestinal
Endoscopy, Huadong Hospital, Fudan University, for their assistance with data
collection and clinical annotation. The authors also thank colleagues at the
College of Computer and Data Science, Fuzhou University, for helpful discussions
and technical support.

\section*{Funding}

This work was supported in part by the Start-up Fund for Scientific Research of Fuzhou University (Grant No. 511530), the National Natural Science Foundation of China (Grant Nos. 62501160 and 82400624), the Young and Middle-aged Teacher Education Research Project of the Fujian Provincial Department of Education (Grant No. 602819), and the Clinical Research Projects of the Shanghai Municipal Health Commission (Grant Nos. 20244Y0151 and 202440154).

The funders had no role in the study design, data collection and analysis, decision to publish, or preparation of the manuscript.

\section*{CRediT authorship contribution statement}

Yi Xiao: Methodology, Software, Validation, Formal analysis, Visualization,
Writing--original draft.

Zhiyu Dong: Data curation, Investigation, Clinical validation,
Writing--review \& editing.

Chenye Zheng: Software, Validation, Formal analysis, Visualization,
Writing--original draft.

Sheng Lian: Methodology, Supervision, Writing--review \& editing.

Danian Ji: Resources, Data curation, Clinical supervision,
Project administration, Writing--review \& editing.

Linhai Zhuo: Conceptualization, Methodology, Supervision, Funding acquisition,
Project administration, Writing--review \& editing.

\section*{Declaration of competing interest}

The authors declare that they have no known competing financial interests or personal relationships that could have appeared to influence the work reported in this paper.

\section*{Data availability}

The data that support the findings of this study are not publicly available due to patient privacy and institutional ethics restrictions. De-identified derived data, implementation details, and trained model information may be made available from the corresponding author upon reasonable request and subject to institutional approval.

\section*{Declaration of generative AI and AI-assisted technologies in the manuscript preparation process}

During the preparation of this work, the authors used OpenAI ChatGPT to assist with language editing, improving clarity, and organizing the manuscript. After using this tool, the authors reviewed and edited the content as needed and take full responsibility for the content of the publication.

\bibliographystyle{cas-model2-names}
\bibliography{cas-refs}

\end{document}